%% file: main.tex
\documentclass[10pt,twocolumn,letterpaper]{article}

\usepackage[pagenumbers]{cvpr}

\input{preamble}
\usepackage{chapterbib}

\definecolor{cvprblue}{rgb}{0.21,0.49,0.74}
\usepackage[pagebackref,breaklinks,colorlinks,allcolors=cvprblue]{hyperref}

\def\confName{CVPR}
\def\confYear{2027}

\title{CIRCA: Learning Scene-Grounded Motion Agents for Long-Horizon Human-Object-Scene Interaction}

\author{Zipeng Li$^{1}$\enspace Yifan Wu$^{1}$\enspace Huaijin Pi$^{1}$\enspace
Zhouyingcheng Liao$^{1,2}$\enspace Taku Komura$^{1,\dagger}$\enspace Wenjia Wang$^{1,\dagger}$\\[2pt]
\normalsize $^{1}$The University of Hong Kong \quad $^{2}$Miro Dynamics\\[2pt]
\normalsize\href{https://li-zp21.github.io/CIRCA/}{https://li-zp21.github.io/CIRCA/}}

\makeatletter
\patchcmd{\@maketitle}{\vspace*{24pt}}{\vspace*{10pt}}{}{}
\patchcmd{\@maketitle}{\vskip .375in}{\vskip .15in}{}{}
\patchcmd{\@maketitle}{\vspace*{12pt}}{\vspace*{-2pt}}{}{}
\g@addto@macro\@maketitle{\input{fig/teaser}}
\makeatother

\begin{document}
\include{body}
\include{supp}
\end{document}

%% file: preamble.tex
\newcommand{\mypara}[1]{\par\noindent\textbf{#1}\enspace\ignorespaces}
\usepackage{siunitx}
\usepackage{multirow}
\usepackage{colortbl}

%% file: fig/teaser.tex
\begin{center}
\vspace{-6pt}
\includegraphics[width=0.95\textwidth]{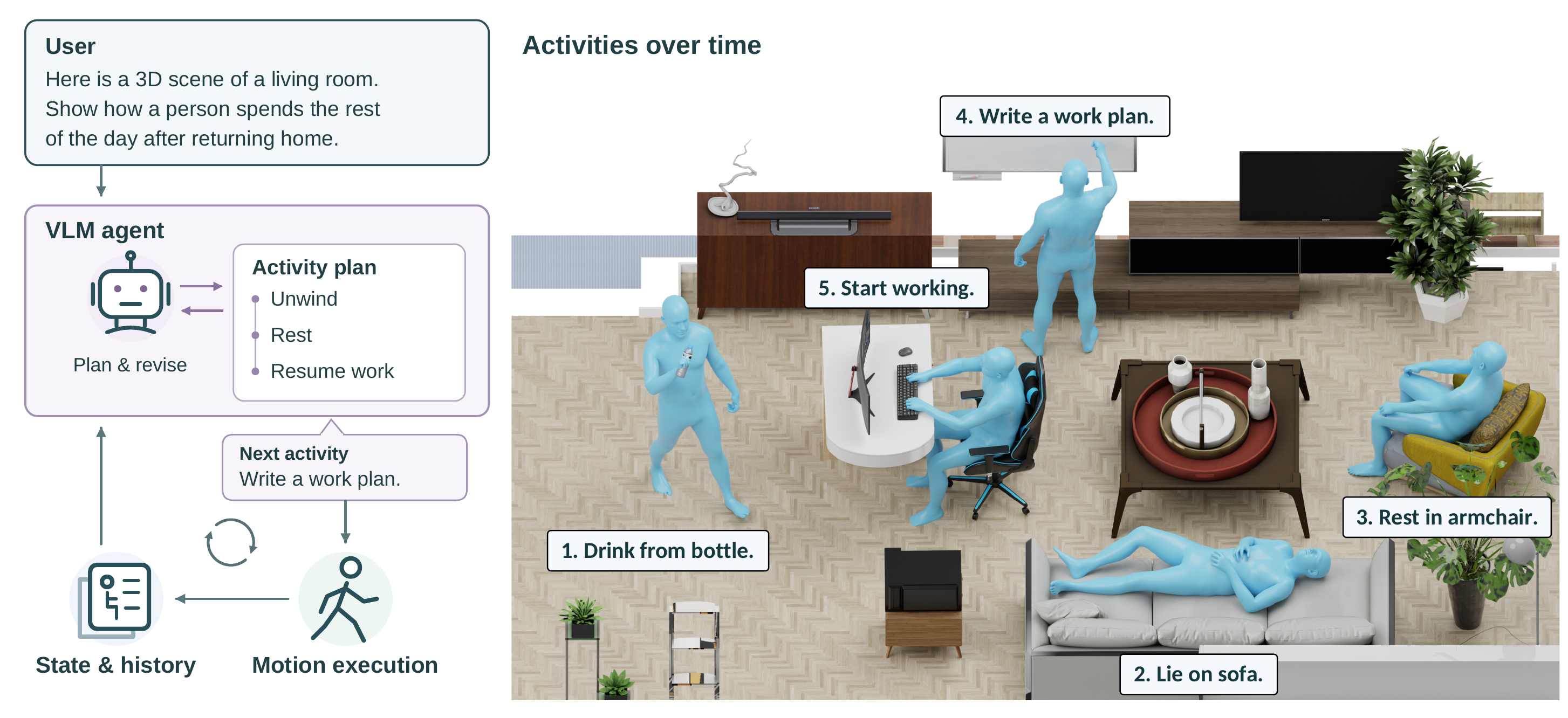}\par
\captionsetup{hypcap=false}
\captionof{figure}{CIRCA generates continuous human--object--scene interaction from a high-level request. Here, a person returns home, rests, and resumes work. A VLM maintains a coarse activity plan and selects successive subtasks using scene renderings and execution history. The motion executor repeatedly updates body and scene conditions while carrying out each subtask, then returns its outcome to guide the VLM's next decision.}
\label{fig:teaser}
\end{center}
\vspace{-6pt}

%% file: body.tex
\maketitle
{\renewcommand{\thefootnote}{\ensuremath{\dagger}}\footnotetext{Corresponding authors.}}
\input{sec/0_abstract}
\input{sec/1_intro}
\input{sec/2_related}
\input{sec/3_method}
\input{sec/4_experiments}
\input{sec/5_conclusion}
\clearpage
\input{sec/6_llm_statement}
{\small
\bibliographystyle{ieeenat_fullname}
\bibliography{main,refs_paper2}}

%% file: sec/0_abstract.tex
\begin{abstract}
Generating human motion for a high-level request such as ``stay home and enjoy a relaxing weekend'' requires a virtual human to choose and carry out activities in a 3D scene.
The agent determines activities and interaction targets as execution progresses.
A planner can determine what to do and where, but its motion model must interpret local 3D geometry and continue from self-generated states that drift from recorded training motion.
We present CIRCA, a hierarchical system with closed-loop subtask planning and motion execution.
A vision-language agent maintains a coarse activity plan and uses current observations and execution history to select the next subtask with spatial goals and routes.
Within each subtask, the motion executor repeatedly generates motion from updated body and scene states; the subtask outcome then guides the agent's next decision.
A motion language model, initialized from a pretrained point-cloud language model, reads the subtask, the local scene point cloud and its own recent motion, and predicts discrete codes that a conditioned tokenizer decodes into full-body motion.
To continue from its own drifted states, the motion language model is trained with rollout correction.
We evaluate all methods on long-horizon tasks in unseen scenes under a unified protocol.
CIRCA completes more subtasks and full episodes than the strongest baseline, with less scene penetration.
\end{abstract}

%% file: sec/1_intro.tex
\section{Introduction}
\label{sec:intro}

Enabling virtual humans to carry out everyday activities in 3D environments is important for virtual and augmented reality applications.
For example, a user could scan their home and ask a virtual human to ``stay home and enjoy a relaxing weekend'' in the resulting 3D environment.
The virtual human would then choose and carry out a sequence of activities, such as picking up a book, reading on a sofa, and watching television.
In this work, we study this task of enabling virtual humans to autonomously plan and execute activities in a given raw scanned 3D scene, following high-level user instructions and generating sustained human--object--scene interaction.

This setting presents challenges in both grounding activities and sustaining their execution.
First, the system must ground high-level activities in a raw scanned scene by identifying relevant objects and determining where to interact.
Existing scene-conditioned and multimodal motion models~\cite{trumans,lingo,hsigpt,hsigpt2} typically formulate motion generation under pre-specified scene and interaction conditions.
This formulation does not directly address autonomous activity selection and grounding from open-ended requests in raw scans.
Second, activities unfold through interdependent subtasks: each decision must account for what preceding execution actually achieved, and each motion must continue from the resulting body state.
Scene-aware motion models~\cite{scemos,hosig,infbagel} provide geometric control for navigation and interaction, while HSI-Agent~\cite{hsiagent} incorporates planning context and long-sequence composition.
However, scene conditioning, temporal composition, and high-level feedback do not by themselves address the mismatch between recorded training histories and the self-generated body histories encountered during successive interactions.

We present CIRCA, an agentic framework with two coupled closed loops for sustained human--object--scene interaction from high-level intent.
At the planning level, a VLM maintains a coarse activity plan and uses rendered scene views and execution history to select the next subtask with spatial goals and routes.
For example, having breakfast involves successive subtasks such as approaching a refrigerator, opening its door, and retrieving milk; each outcome informs the next decision.
At the motion level, a scene-aware motion language model (MotionLM) built on a pretrained point-cloud language model and a conditioned decoder repeatedly generate motion from updated local geometry, body history, and route and wrist targets.
This loop supports continuous motion toward the selected goals, while subtask completion or failure returns control to the VLM.
To make motion continuation robust to self-generated states, rollout correction trains the MotionLM on its own body histories while keeping the tokenizer fixed.

We evaluate CIRCA on long-horizon interaction tasks in unseen scenes from the TRUMANS dataset~\cite{trumans}.
CIRCA outperforms the strongest baseline in task completion with less scene penetration.
We also evaluate with goals planned by a vision-language model instead of annotated ones, and test on held-out LINGO~\cite{lingo} scenes to assess cross-dataset generalization.
We further examine interaction precision and motion quality, evaluate visual goal and route planning, and isolate the effects of rollout correction, scene conditioning, and arrival-based subtask switching.
We also evaluate how the system refines hand--object contact through iterative visual and geometric feedback.

To summarize, our contributions are:
\begin{enumerate}
\item We present CIRCA, a framework coupling closed-loop subtask planning and motion execution for sustained human--object--scene interaction. A vision-language agent grounds successive subtasks in raw scene renderings and revises its activity plan using execution outcomes and interaction history.
\item We build a scene-aware motion language model on a pretrained point-cloud language model, combining local 3D geometry with task conditions and recent body history to predict motion codes. A conditioned decoder translates these codes into full-body motion with route and wrist-target guidance for human--object--scene interaction.
\item We introduce rollout correction for the MotionLM, training it to continue from its own generated body histories while keeping the tokenizer fixed. This improves the completion of successive interactions and long-horizon tasks.
\end{enumerate}

%% file: sec/2_related.tex
\section{Related Work}
\label{sec:related}

\mypara{Human--object--scene motion synthesis.}
Early work studies scene-constrained pose estimation~\cite{prox}, sitting~\cite{samp}, and language-driven interaction~\cite{humanise}.
DIMOS~\cite{dimos} and Sitcom-Crafter~\cite{sitcomcrafter} compose locomotion and interaction modules.
TRUMANS~\cite{trumans} uses local occupancy and action goals; LINGO~\cite{lingo} adds language and stage scheduling, while TeSMo~\cite{tesmo} and SceMoS~\cite{scemos} integrate navigation planning.
HOSIG~\cite{hosig} addresses object carrying, and InfBaGel~\cite{infbagel} updates scene occupancy during generation.
SceneMI~\cite{scenemi}, DeSeG~\cite{deseg}, and Dyn-HSI~\cite{dynhsi} study in-betweening, multi-stage interaction, and dynamic scenes.
Physics-based methods~\cite{unihsi,closd,tokenhsi,sims} support closed-loop interaction in simulation.
For token-based generation, T2M-GPT~\cite{t2mgpt} and MotionGPT~\cite{motiongpt} autoregressively predict quantized motion, while HSI-GPT~\cite{hsigpt} and HSI-GPT-2~\cite{hsigpt2} incorporate point-cloud inputs, mainly for single scene interactions.

\mypara{Agent-based interaction planning.}
Motion-Agent~\cite{motionagent} decomposes descriptions into motion-model calls; CoMA~\cite{coma} revises motion through VLM feedback on renderings and text. Neither uses scene geometry.
InteractAgent~\cite{interactagent} uses execution renderings and planning--execution histories to continue, redo, or replan with a frozen motion executor.
FantasyHSI~\cite{fantasyhsi} reconstructs 3D motion from videos conditioned on human--scene renderings and uses a critic to backtrack and revise plans.
ZeroHSI~\cite{zerohsi} reconstructs interactions from generated videos.
World2HOSI~\cite{world2hosi} converts activity scripts into motion-expert conditions and maintains scene state across stages.
CIRCA couples execution-informed planning with a MotionLM trained on self-generated body histories and conditioned on local point clouds, metric routes, and wrist targets.

\mypara{Training on self-generated states.}
Teacher forcing conditions sequence prediction on ground-truth prefixes during training, creating a distribution mismatch when inference uses model-generated prefixes.
Scheduled sampling~\cite{scheduledsampling} addresses this exposure bias by introducing generated tokens during training.
In imitation learning, DAgger~\cite{dagger} collects policy-visited states and obtains expert action labels.
Our rollout correction addresses the corresponding mismatch in body histories: it trains the MotionLM on self-generated body states with supervision derived from source recordings.
This is compatible with teacher forcing over target motion tokens; model parameters remain fixed at inference.

%% file: sec/3_method.tex
\section{Method}
\label{sec:method}

\begin{figure*}[t]
\centering
\includegraphics[width=1\textwidth]{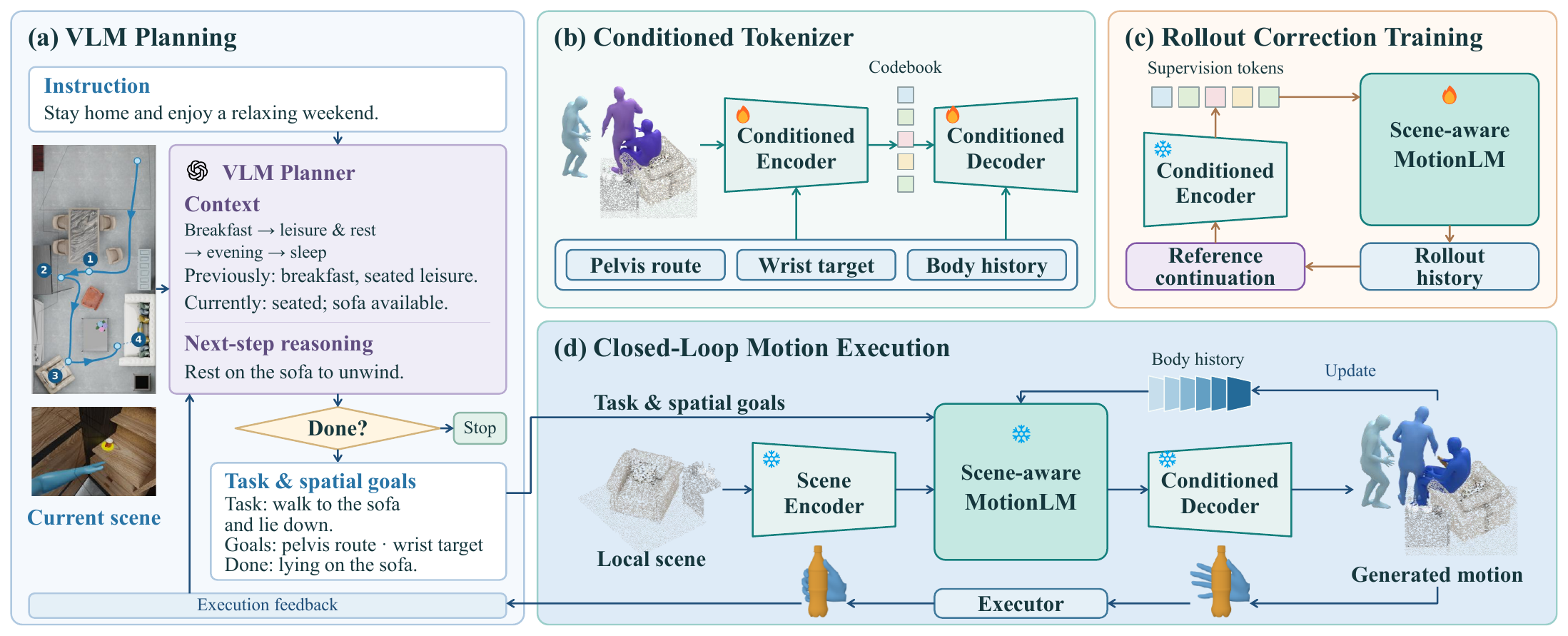}\par
\caption{Overview of CIRCA. (a) The VLM selects successive subtasks and spatial goals using a coarse activity plan, scene images, and execution history. (b) The tokenizer encodes and decodes motion conditioned on pelvis routes, wrist targets, and body history. (c) Rollout correction trains only the MotionLM on self-generated histories with reference continuations encoded by the frozen tokenizer. (d) The motion loop updates local geometry, task conditions, and body history; each subtask outcome feeds back to the VLM. Flames and snowflakes denote trainable and frozen modules. All parameters remain fixed at inference.}
\label{fig:overview}
\end{figure*}

CIRCA couples VLM subtask planning with closed-loop motion execution (\cref{fig:overview}).
The planner maintains a coarse activity plan and selects each subtask from scene observations and execution history.
The scene-aware motion language model (MotionLM) and conditioned decoder repeatedly generate motion from updated local geometry and body history under route and wrist-target guidance.
Each subtask outcome informs the VLM's next decision; rollout correction trains motion continuation from self-generated histories with the tokenizer fixed.

\subsection{Problem Formulation}
\label{sec:method:task}

Given a 3D scene $\mathcal{S}$, a high-level instruction $\mathcal{I}$, and an initial body history $\mathbf{h}_0$, our goal is to generate a continuous motion sequence $\mathbf{X}=(\mathbf{x}_1,\dots,\mathbf{x}_T)$ that realizes the instruction through human--object--scene interactions.
The scene provides the geometry and initial arrangement of furniture and objects; the instruction leaves the specific activities and targets to be determined during execution.

At decision step $k$, the planner maintains a coarse activity plan $\mathcal{P}_k$ and an interaction history $\mathcal{H}_k$.
This history records executed subtasks, their outcomes, and resulting state changes, including failures.
Each activity comprises subtasks selected progressively; $\tau_k$ denotes the subtask selected at decision step $k$.
Each subtask specifies an action description and spatial conditions: a pelvis route for walking, a pelvis position and heading for sitting or standing up, or a wrist target for hand interactions.

We represent motion as a sequence of SMPL-X~\cite{smplx} body poses.
Following MotionStreamer~\cite{motionstreamer}, each frame encodes root motion and body-joint positions, velocities, and rotations.
Recent frames form the body history $\mathbf{h}_t$ for motion continuation; $\mathcal{H}_k$ records interaction outcomes for planning.

\subsection{Closed-Loop Subtask Planning}
\label{sec:method:plan}

The VLM planner observes $\mathcal{O}_k$: top-down and egocentric renderings of the current raw scene mesh, together with the person's position and heading.
It uses these images directly for scene understanding and target localization, without object detection, segmentation, bounding boxes, semantic inventories, or predefined interaction points.
We use \texttt{gpt-6-astra}~\cite{openai2026astra}; the prompt and output format are provided in the supplementary material.

\mypara{Activity plans and next-subtask selection.}
The VLM initializes a coarse activity plan $\mathcal{P}_0$ from the instruction and observation, such as having breakfast followed by work.
At each decision step, it revisits this plan using the current observation $\mathcal{O}_k$ and accumulated interaction history $\mathcal{H}_k$:
\begin{equation}
(\mathcal{P}_{k+1},\tau_k)
=\pi\big(\mathcal{I},\mathcal{O}_k,\mathcal{H}_k,\mathcal{P}_k\big),
\label{eq:planner}
\end{equation}
where $\mathcal{P}_{k+1}$ is the revised activity plan and $\tau_k$ is the next execution subtask.
Top-down views guide target selection, navigation waypoints, and facing directions; egocentric views locate interaction points.
A provisional short-term subtask sequence provides look-ahead context for motion transitions, but the next subtask is confirmed or revised after execution feedback.

\mypara{Pixel-to-3D goal mapping.}
We render the top-down view with an orthographic camera at a fixed pixel-to-meter scale, allowing predicted waypoints to be mapped to horizontal scene coordinates.
Egocentric renderings are primarily used to inspect movable rigid objects, hinged parts (e.g., doors), and sliding parts (e.g., drawers).
The VLM selects a target interaction pixel in these views.
Camera parameters define a ray through this pixel; its intersection with the mesh gives the 3D interaction target.
These spatial goals accompany the subtask action defined in \cref{sec:method:task}.

\mypara{Replanning after subtask execution.}
After each subtask completes or times out, its outcome and updated body, scene, and object states update $\mathcal{H}_k$ to $\mathcal{H}_{k+1}$, including failed attempts.
The VLM uses this history and current observations to select the next subtask, retry a failure, or revise the activity plan.
The executor checks subtask completion; the VLM decides when to advance to another activity or end the overall instruction (\emph{Done?} in \cref{fig:overview}(a)).

\subsection{Conditioned Motion Tokenizer}
\label{sec:method:tok}

The MotionLM predicts discrete codes, while the planner and executor specify continuous routes and interaction targets.
Our tokenizer connects these representations by making motion encoding and decoding conditional on the spatial requirements of execution.
This gives the decoder explicit guidance on where the body should move and where the hands should reach, alongside the predicted motion codes.
A motion VQ-VAE~\cite{motiongpt} compresses a motion segment, including its body movement and spatial trajectory, into discrete codes.
We provide the route and wrist targets explicitly to both its encoder and decoder, giving spatial control a direct path into motion reconstruction.

\mypara{Conditional encoding and decoding.}
For a motion window of $H$ frames, an encoder $E$ and quantizer $Q$ produce codes $\mathbf{z}$, which a decoder $D$ maps back to motion:
\begin{equation}
\begin{aligned}
\mathbf{z} &= Q\big(E(\mathbf{x}_{t+1:t+H};\mathbf{c}_t)\big), \\
\hat{\mathbf{x}}_{t+1:t+H} &= D(\mathbf{z};\mathbf{c}_t).
\end{aligned}
\label{eq:tokenizer}
\end{equation}
The condition $\mathbf{c}_t$ comprises the pelvis route, wrist targets, a short body history preceding the window, and body shape.
The encoder learns codes under these spatial requirements, and the decoder responds directly to them; history and body shape specify the starting motion and person's geometry.
We inject these conditions into each layer of the encoder and decoder through feature-wise scaling and shifting.

\mypara{Spatial conditions.}
The pelvis route specifies horizontal displacement and heading changes over time.
Wrist conditions specify each hand's target in the body frame, together with target availability and planned contact-phase indicators.
During tokenizer training, the phase indicators are derived from the contact frames of the recorded interactions.
At inference, the executor constructs them from the hand subtask's planned contact time and the elapsed execution time.
The decoder jointly generates pelvis motion and the remaining body joints under these conditions.
Training routes are constructed with the same route generator used during execution, with timing fitted to each recording, so the tokenizer learns with the form of spatial guidance it will receive at test time.

\mypara{Counterfactual conditioning.}
In reconstruction training, codes and conditions describe the same recorded motion, so reconstruction alone does not require the decoder to respond to changes in the conditions.
We therefore keep a recording's codes fixed and modify its route or wrist targets:
\begin{equation}
\hat{\mathbf{x}}'_{t+1:t+H}=D(\mathbf{z};\mathbf{c}'_t),
\label{eq:tokenizer:counterfactual}
\end{equation}
where $\mathbf{c}'_t$ changes the route speed or turning, or shifts a wrist target.
We train the decoded pelvis or wrist to follow the modified condition, together with pose and foot-contact constraints that regularize the movement and penalize foot sliding.
For example, shifting a wrist target while retaining the codes trains the decoder to adjust the reach to the new location.

\mypara{Reconstruction and temporal continuity.}
We train the tokenizer with motion reconstruction and quantization objectives alongside the counterfactual constraints.
Training uses pairs of overlapping windows, with losses on joint positions and velocities around the boundary where their executed portions are joined.
We gradually replace the second window's recorded history with motion decoded from the first, training continuation from a generated starting state.

Once trained, the tokenizer remains fixed during MotionLM training and rollout correction.

\subsection{Scene-Aware Motion Language Model}
\label{sec:method:lm}

We build our MotionLM on a pretrained language backbone with a point-cloud encoder~\cite{spatiallm}, conditioning motion generation on local scene geometry and task context.
We extend its vocabulary with the discrete motion codes defined by the tokenizer in \cref{sec:method:tok}.
The resulting model predicts subsequent motion from three inputs: the local scene, recent body history, and task context.

\mypara{Scene conditioning.}
Spatial goals specify where an interaction should take place, while local scene geometry describes the surrounding surfaces that the body must interact with.
At each step, a body-centered point cloud from the updated scene captures changes in object positions and articulated-part configurations.
A pretrained Sonata~\cite{sonata} encoder maps the points into geometric features, which a learned projector converts into scene tokens.

\mypara{Body history.}
The recent history $\mathbf{h}_t$ provides the body's current posture, motion, and position relative to the local scene.
A learned linear projection maps each frame's continuous body features to an input token.

\mypara{Task conditioning.}
The task prompt describes the current action together with its spatial goal, expressed in body-relative coordinates aligned with the current heading.
For walking, it includes samples of the planned route.
Elapsed time, the provisional next subtask, and hand-held object states describe execution progress.
These conditions are represented as text tokens and combined with the scene and body-history tokens as input to the MotionLM.

\mypara{Motion prediction and training.}
Given the combined input $\mathbf{u}_t$, the model autoregressively predicts the motion codes for the next segment.
For supervised training, we encode the recorded continuation with the conditioned tokenizer, using the corresponding planned route and wrist targets to obtain reference codes $\mathbf{z}^{*}=(z_1^{*},\ldots,z_M^{*})$.
We minimize the token cross-entropy,
\begin{equation}
\mathcal{L}_{\mathrm{CE}}
= -\sum_{i=1}^{M}\log p_{\theta}\big(z_i^{*}\mid z_{<i}^{*},\mathbf{u}_t\big),
\label{eq:motionlm}
\end{equation}
averaged over training windows.

We fine-tune the language model and input projection layers while keeping the point-cloud encoder and tokenizer fixed.

\subsection{Closed-Loop Motion Execution}
\label{sec:method:exec}

At each prediction step, the executor updates the task prompt, local scene crop, and body history from the generated state.
The MotionLM and conditioned decoder generate a segment; an initial portion is executed before the next prediction.
At each subtask's start, the executor constructs a pelvis route using the current body position, heading, and velocity together with the planned spatial conditions.
The decoder receives route and wrist-target conditions for its prediction window, using the provisional next subtask for look-ahead when the window crosses a boundary.

Targeted interactions complete when the generated body meets the position and pose requirements (\cref{sec:exp:protocol}); walking and pose holding follow their specified durations.
Completion or timeout returns the outcome to the VLM to confirm the next subtask or revise the plan.
The executor updates object poses and articulated-part states through hand--object attachment and release and hand-driven part motion.
Each confirmed subtask continues from the generated body state and updated scene; provisional motion beyond a boundary is regenerated if the plan changes.
Generation stops when the VLM judges the overall instruction complete or the total generation budget is exhausted.

\mypara{Hand grasp refinement.}
With the wrist and body fixed, a VLM agent refines finger joint angles from multi-view hand--object renderings and geometric feedback on contact, penetration, and joint limits.
Local joint probes guide its updates, and the agent decides when to stop.
Interpolation in a hand VAE's latent space produces smooth transitions to the refined grasp.
Implementation details and evaluations are provided in the supplementary material.

\subsection{Rollout Correction Training}
\label{sec:method:dagger}

\input{tables/main}

Training on recorded histories and executing from generated histories expose the MotionLM to different starting states.
For example, sitting begins from the position, heading, and pose reached by the model's own walk, which may differ from the recorded approach.
Rollout correction trains subsequent motion prediction on these encountered states, addressing the changes in starting conditions that arise across a task sequence.

\mypara{Rollout collection.}
Following the data aggregation principle of DAgger~\cite{dagger}, we run the current MotionLM on task sequences corresponding to the source training recordings, using the execution loop in \cref{sec:method:exec}.
At each prediction step, we save the body history, task prompt, and local scene features as the model input $\mathbf{u}_t$ defined in \cref{sec:method:lm}.
These collected inputs form the training input branch in \cref{fig:overview}.

\mypara{Reference supervision.}
For each collected input, we match the generated body's progress to a corresponding stage of the same subtask in the source recording.
Sitting and standing up use pelvis height to identify the stage; hand approaches use the wrist's distance to the interaction target.
The subsequent recorded motion provides a reference continuation.
Where route guidance is available, we replace the reference segment's horizontal pelvis-motion and heading channels with those of the executor's current route, while retaining the remaining recorded motion features, to obtain $\tilde{\mathbf{x}}^{\mathrm{ref}}_t$.
The conditioned tokenizer then encodes this reference segment using the generated body history, current route and wrist targets, and body shape as conditions:
\begin{equation}
\mathbf{z}^{*}_t = Q\!\left(E\!\left(
\tilde{\mathbf{x}}^{\mathrm{ref}}_t;\mathbf{c}^{\mathrm{roll}}_t
\right)\right),
\label{eq:rolloutlabels}
\end{equation}
where $\mathbf{c}^{\mathrm{roll}}_t$ denotes these conditions.
The resulting training pair $(\mathbf{u}_t,\mathbf{z}^{*}_t)$ combines the collected scene, task, and generated history as input with reference continuation codes as supervision.

\mypara{Mixed training.}
We combine the rollout samples $\mathcal{D}_{\mathrm{roll}}$ with the original recorded samples $\mathcal{D}_{\mathrm{rec}}$ and fine-tune the MotionLM using the token prediction objective from \cref{sec:method:lm}:
\begin{equation}
\mathcal{L}_{\mathrm{RC}} = (1-\lambda)\mathcal{L}_{\mathrm{CE}}(\mathcal{D}_{\mathrm{rec}})
+ \lambda\mathcal{L}_{\mathrm{CE}}(\mathcal{D}_{\mathrm{roll}}),
\label{eq:rolloutcorrection}
\end{equation}
where $\mathcal{L}_{\mathrm{CE}}(\mathcal{D})$ averages the loss in \cref{eq:motionlm} over dataset $\mathcal{D}$, and $\lambda$ controls the share of rollout samples.
Recorded samples retain the demonstrated motion repertoire; rollout samples train continuation from states encountered during execution.
The tokenizer remains fixed during this update.

%% file: tables/main.tex
\begin{table*}[!t]
\centering
\footnotesize
\setlength{\tabcolsep}{5pt}
\scalebox{0.95}{%
\begin{tabular}{@{}l l ccccccc cccc@{}}
\toprule
\multirow{2}{*}{Evaluation setting} & \multirow{2}{*}{Method} & \multicolumn{7}{c}{Success (\%) $\uparrow$} & Goal accuracy & Collision & \multirow{2}{*}{Skate $\downarrow$} & \multirow{2}{*}{FID $\downarrow$} \\
\cmidrule(lr){3-9}
& & Episode & Subtask & Sit & Stand & Pick & Place & Part & (\%) $\uparrow$ & (\%) $\downarrow$ & & \\
\midrule
\multirow{7}{*}{\shortstack[l]{Test-120\\Annotated goals}} & Recorded motion & 93.3 & 95.9 & 100.0 & 94.7 & 93.1 & 90.7 & 100.0 & 97.8 & 1.3 & 0.164 & 0.00 \\
\cmidrule(l){2-13}
& TRUMANS~\cite{trumans} & 81.7 & 88.5 & 82.9 & 63.2 & 96.6 & \textbf{96.3} & \textbf{100.0} & 95.9 & 18.0 & 0.194 & 3.90 \\
& LINGO~\cite{lingo} & 23.3 & 33.5 & 57.9 & 18.4 & 22.4 & 16.7 & 39.5 & 61.3 & 26.2 & 0.179 & 4.08 \\
& SceMoS~\cite{scemos} & 6.7 & 16.0 & 10.5 & 5.3 & 22.4 & 5.6 & 39.5 & 59.5 & 41.0 & 0.140 & 8.22 \\
& CLoSD~\cite{closd} & 9.2 & 19.3 & 6.6 & 0.0 & 32.8 & 25.9 & 32.6 & 45.7 & 61.8 & 0.246 & 17.49 \\
& InteractAgent~\cite{interactagent} & 0.0 & 1.9 & 0.0 & 0.0 & 0.0 & 0.0 & 11.6 & 12.6 & 37.9 & \textbf{0.078} & 31.26 \\
& Ours & \textbf{86.7} & \textbf{92.6} & \textbf{84.2} & \textbf{84.2} & \textbf{100.0} & \textbf{96.3} & \textbf{100.0} & \textbf{97.0} & \textbf{10.5} & 0.187 & \textbf{3.79} \\
\midrule
\multirow{3}{*}{\shortstack[l]{Transfer-237\\Annotated goals}} & TRUMANS~\cite{trumans} & 64.6 & 64.0 & 39.7 & 39.5 & \textbf{100.0} & \textbf{98.2} & -- & 85.8 & 22.3 & 0.062 & -- \\
& LINGO~\cite{lingo} & 13.1 & 15.0 & 19.1 & 16.0 & 8.5 & 14.3 & -- & 58.3 & 33.5 & \textbf{0.040} & -- \\
& Ours & \textbf{94.1} & \textbf{95.4} & \textbf{91.2} & \textbf{96.3} & 98.9 & \textbf{98.2} & -- & \textbf{98.6} & \textbf{19.8} & 0.120 & -- \\
\midrule
\multirow{3}{*}{\shortstack[l]{Transfer-237\\VLM-planned goals}} & TRUMANS~\cite{trumans} & 73.0 & 73.0 & 56.6 & 55.6 & 97.9 & 96.4 & -- & 90.7 & 31.5 & 0.072 & -- \\
& LINGO~\cite{lingo} & 22.4 & 25.1 & 33.1 & 18.5 & 18.1 & 26.8 & -- & 64.3 & 38.4 & \textbf{0.043} & -- \\
& Ours & \textbf{96.2} & \textbf{97.3} & \textbf{93.4} & \textbf{98.8} & \textbf{100.0} & \textbf{100.0} & -- & \textbf{99.7} & \textbf{26.6} & 0.149 & -- \\
\bottomrule
\end{tabular}%
}
\vspace{-3pt}
\caption{Task execution on Test-120 and Transfer-237 with annotated or VLM-planned goals. CIRCA outperforms the compared methods in episode and subtask success while achieving lower collision rates across all three settings. Bold indicates the best result among compared methods within each setting.}
\label{tab:main}
\vspace{-10pt}
\end{table*}

%% file: sec/4_experiments.tex
\section{Experiments}
\label{sec:exp}

\subsection{Datasets and Metrics}
\label{sec:exp:data}
\label{sec:exp:protocol}

\mypara{Datasets.}
We train on 620 recordings from the TRUMANS dataset~\cite{trumans} and evaluate on two benchmarks: \emph{Test-120}, comprising 120 episodes from held-out TRUMANS scenes, and \emph{Transfer-237}, comprising 237 episodes from 19 scenes of the LINGO dataset~\cite{lingo} for cross-dataset evaluation.
We partition the TRUMANS dataset by scene family, keeping variants of the same room in the same split.
Each episode contains a sequence of subtasks, covering walking, sitting down, standing up, picking up and placing objects, and, in Test-120, operating articulated parts such as doors and drawers.
All retrained methods use the same training split, and Transfer-237 is evaluated without training on the LINGO dataset.

\input{fig/qualitative_comparison}

\mypara{Task performance.}
We report \emph{Episode success}, the percentage of episodes in which all subtasks are completed, and \emph{Subtask success}, the percentage of successful goal-directed interaction subtasks, both overall and by action type.
Sitting and standing up are judged by pelvis position, body heading, and pose; hand interactions are judged by wrist proximity to the target.
\emph{Goal accuracy} measures the percentage of goal-directed subtasks whose minimum pelvis- or wrist-to-target distance falls within a prescribed spatial tolerance.
To assess geometric precision, we additionally report minimum pelvis-to-target distance and final heading error for sitting and standing up, and minimum wrist-to-object-surface distance for hand interactions.

\mypara{Motion quality.}
\emph{Collision} is the percentage of executed subtasks in which body penetration into the scene exceeds a prescribed tolerance, excluding permitted seated and hand-target contacts.
\emph{Skate} measures the fraction of frames with foot sliding near the floor.
\emph{FID} measures the distributional distance between generated and recorded motion features, using a motion encoder trained contrastively on the TRUMANS training split.
All methods are evaluated with the same metrics; detailed success criteria and metric settings are provided in the supplementary material.

\subsection{Comparison with Existing Methods}
\label{sec:exp:baselines}
\label{sec:exp:main}

\mypara{Compared methods.}
We compare CIRCA with scene-conditioned motion generators TRUMANS~\cite{trumans}, LINGO~\cite{lingo}, and SceMoS~\cite{scemos}, the physics-based controller CLoSD~\cite{closd}, and the language-agent framework InteractAgent~\cite{interactagent}.
TRUMANS, LINGO, and SceMoS are retrained on our training split; CLoSD and the Motion-Agent executor of InteractAgent use released weights.
We adapt TRUMANS, LINGO, and CLoSD to execute the supplied subtask goals and routes.
For SceMoS, the executor provides the horizontal pelvis trajectory and heading, while the model generates pelvis height and body pose.
Our InteractAgent reproduction uses InteractAgent's own planner and reflection procedure, with GPT-6-astra~\cite{openai2026astra} replacing GPT-4o. Its planner receives scene images and task text and generates its own action plan; it does not use CIRCA's planner or receive the supplied coordinate targets and routes.
On Test-120, all methods are evaluated against annotated goals; on Transfer-237, we compare TRUMANS, LINGO, and CIRCA with both annotated and shared VLM-planned goals.
For the planned condition, task instructions are augmented with target descriptions generated from the annotations.
These comparisons evaluate motion execution under the specified task sequences and goal conditions.
Baseline adaptations and model configurations are detailed in the supplementary material.

\mypara{Task execution.}
Table~\ref{tab:main} shows that CIRCA achieves the highest episode and subtask success on Test-120.
It completes 86.7\% of episodes and 92.6\% of interaction subtasks, compared with 81.7\% and 88.5\% for TRUMANS, the strongest baseline on these metrics.
The improvement is particularly pronounced for standing up, where success increases from 63.2\% to 84.2\%, alongside strong performance in picking, placing, and articulated-part interactions.
CIRCA also reduces the collision rate from 18.0\% to 10.5\% and achieves the lowest FID among the compared methods.

\input{tables/goal_precision}

\mypara{Interaction precision.}
CIRCA achieves the smallest wrist-to-object-surface distances across picking, placing, and articulated-part interactions (Table~\ref{tab:precision}).
For picking, the distance decreases from \SI{7.5}{cm} with TRUMANS to \SI{4.3}{cm} with CIRCA.

\mypara{Cross-dataset generalization.}
On Transfer-237, CIRCA retains strong task execution performance without training on the LINGO dataset.
With annotated goals, it achieves 94.1\% episode success and 95.4\% subtask success, compared with 64.6\% and 64.0\% for TRUMANS.
The gains are especially clear for sitting and standing up, while picking and placing remain highly successful.
CIRCA also has the lowest collision rate among the compared methods in this setting.
With shared VLM-planned goals, CIRCA completes 96.2\% of episodes and 97.3\% of subtasks, measured against the supplied plans, compared with 73.0\% on both metrics for TRUMANS.

\mypara{Qualitative comparison.}
Figure~\ref{fig:qualitative} compares CIRCA, TRUMANS, and LINGO on multi-step tasks with VLM-planned goals and routes.
In (a), CIRCA proceeds from cabinet interaction through sitting to standing up, whereas TRUMANS completes sitting but fails to stand up afterward.
In (b), CIRCA follows a more direct return path after standing up, whereas TRUMANS backtracks before approaching the counter.
Case (c) links book pickup, carrying, and placement with subsequent sitting.

\subsection{Planning from Instructions}
\label{sec:exp:gpt}

\input{tables/planning}

\mypara{Target selection and route planning.}
We evaluate the VLM’s ability to translate a specified interaction into a spatial target and an approach route on 100 sitting and placing tasks. The instructions identify targets through appearance, orientation, and spatial relationships.
Table~\ref{tab:planning} compares nearest-category selection with A* routing (\emph{Deterministic}) against three input configurations of the same VLM: object annotations and a numeric map (\emph{Annotations}), those inputs plus scene images (\emph{Images + Annotations}), and scene images without the additional annotations (\emph{Images (ours)}).
The VLM configurations share task instructions and current-state inputs.
\emph{Target} measures correct target selection; \emph{Facing} and \emph{Approach} additionally require an appropriate facing or approach direction for sitting.
\emph{Clearance} measures the mean route-to-obstacle distance.
Evaluation details are provided in the supplementary material.

\mypara{Effect of scene inputs.}
With scene images, the planner achieves 96\% target accuracy, compared with 85\% using annotations alone and 38\% for nearest-category selection.
The benefit extends to how the person approaches the selected object: facing and approach scores both improve by 15.3 percentage points over annotations alone, and the planned routes leave more space around obstacles.
Adding images to the annotation-based input further raises target accuracy from 85\% to 100\%.

\begin{figure}[t]
\centering
\includegraphics[width=\columnwidth]{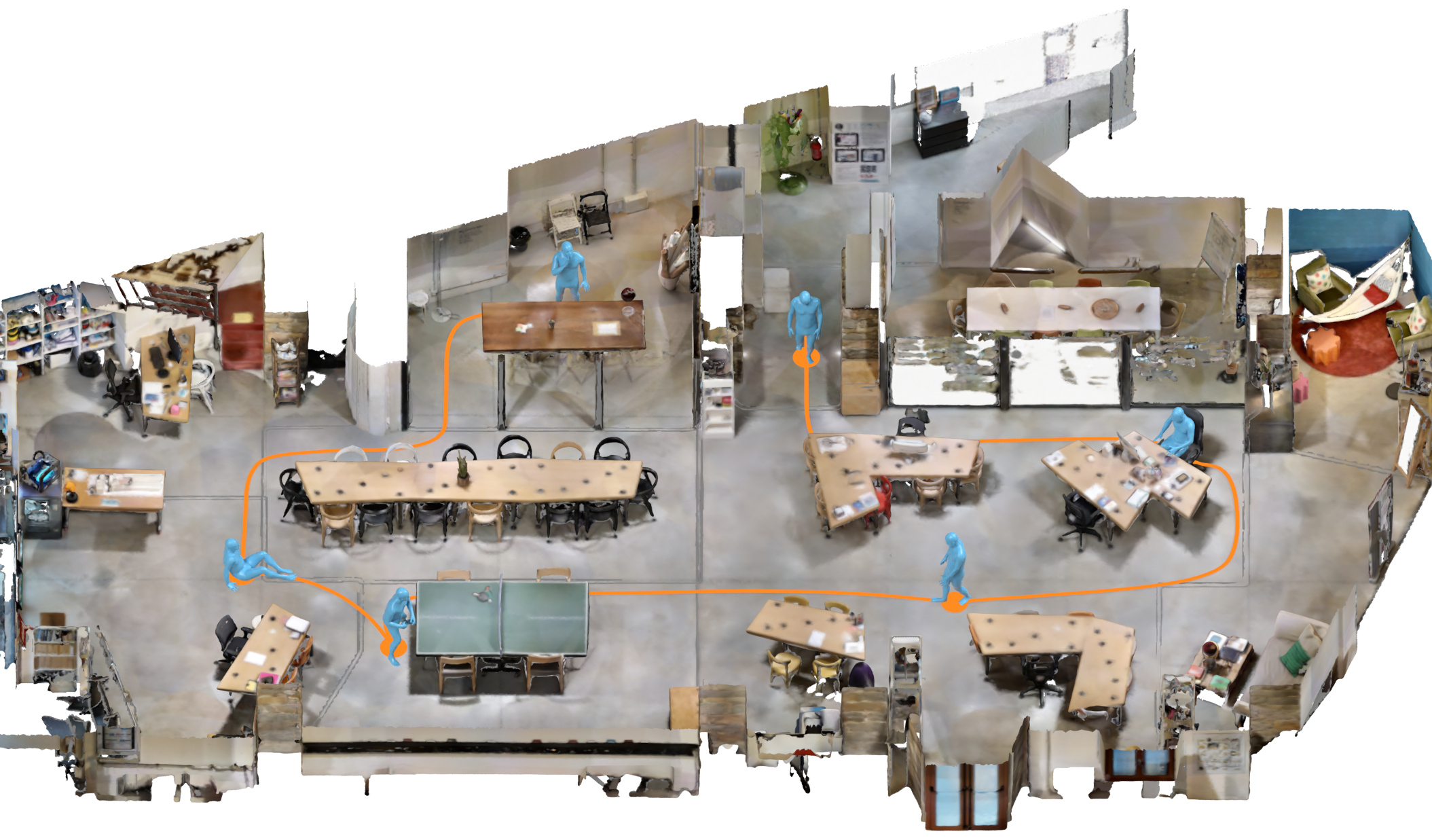}\par
\caption{Motion execution from a complete instruction. The VLM-generated subtasks and routes guide a sequence of interactions in the scene.}
\label{fig:planning_execution}
\end{figure}

Figure~\ref{fig:planning_execution} illustrates motion execution guided by VLM-generated subtasks and routes.

\subsection{Ablation Studies}
\label{sec:exp:ablation}

\input{tables/rollout_correction}

\mypara{Rollout correction.}
Table~\ref{tab:rolloutcorrection} compares the MotionLM before and after rollout correction on both datasets, using annotated tasks and the same executor.
Episode success increases from 58.3\% to 85.0\% on Test-120 and from 75.1\% to 94.1\% on Transfer-237, showing that improved subtask performance translates into more completed interaction sequences.
The gains are particularly clear when one interaction follows another: walking-to-sitting success on Test-120 rises from 42.5\% to 84.9\%, and standing up improves on both datasets.
We also report \emph{Progress}, the fraction of target subtasks completed before the first failure, averaged over episodes.

\begin{figure}[t]
\centering
\includegraphics[width=\columnwidth]{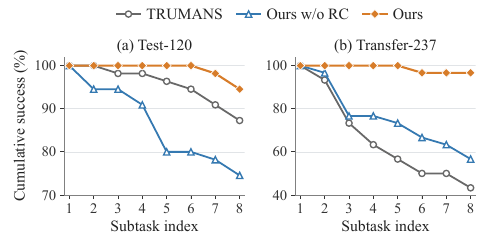}\par
\caption{Cumulative success on subsets of Test-120 (55 episodes) and Transfer-237 (30 episodes), measured as the percentage of episodes completing all target subtasks through each step. Rollout correction maintains higher cumulative success as execution progresses.}
\label{fig:drift}
\vspace{-5pt}
\end{figure}

On the evaluated subsets of Test-120 and Transfer-237, rollout correction maintains higher cumulative success through later subtasks and exceeds TRUMANS at the final step (Figure~\ref{fig:drift}).

\input{tables/point_cloud}

\mypara{Scene conditioning.}
Table~\ref{tab:pointcloud} compares models trained and evaluated with and without local point-cloud features on Test-120, using annotated tasks and the same executor.
With point-cloud conditioning, surface distance decreases from \SI{0.85}{cm} to \SI{0.21}{cm} for sitting and from \SI{9.37}{cm} to \SI{6.94}{cm} for part manipulation.
Placing shows the same trend, while picking remains nearly unchanged.

\mypara{Additional evaluations.}
The supplementary material provides detailed comparisons of arrival-based and timed subtask switching, together with the setup, quantitative results, and visual examples for hand grasp refinement.

%% file: fig/qualitative_comparison.tex
\begin{figure}[t]
\centering
\includegraphics[width=\columnwidth]{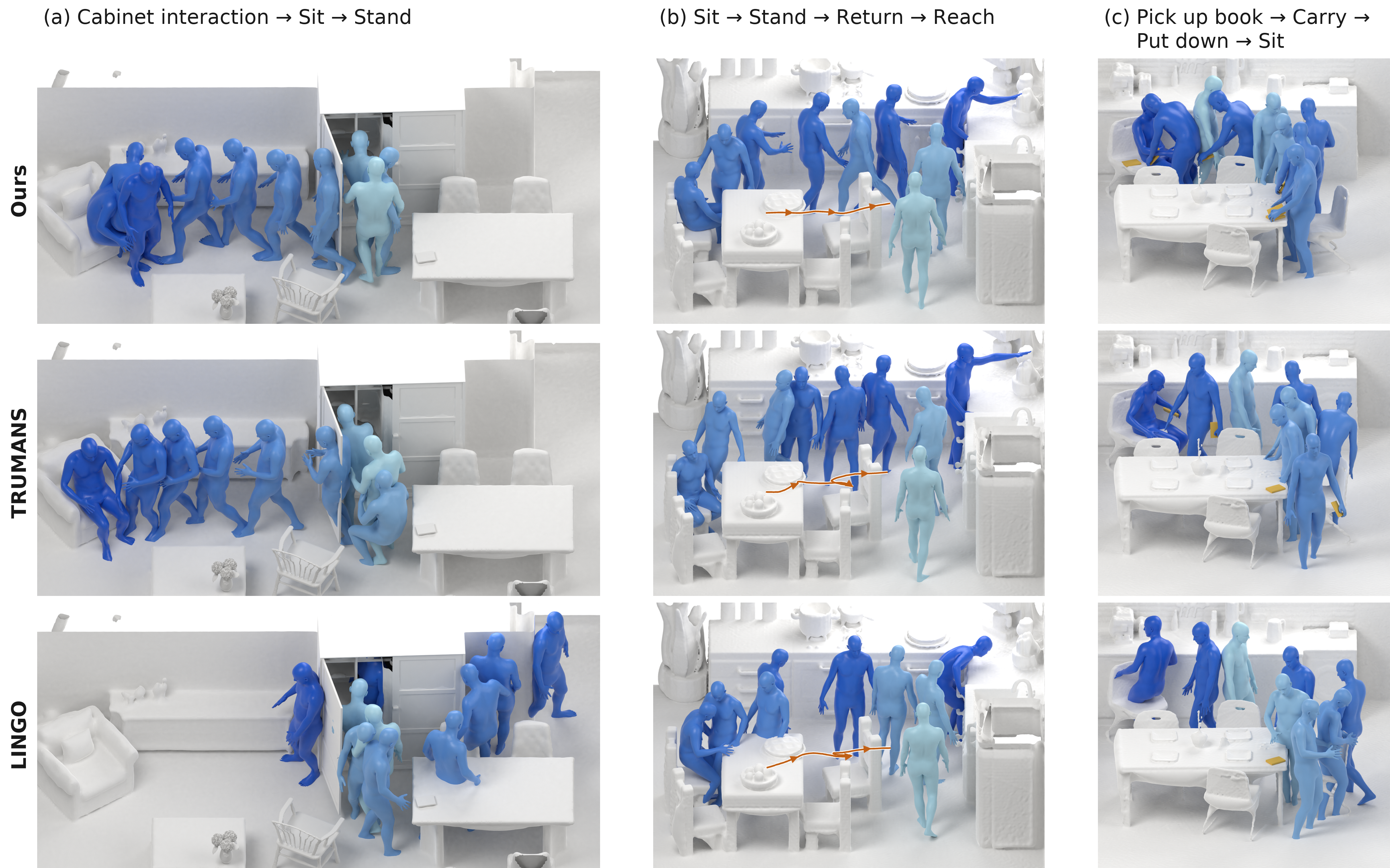}\par
\caption{Qualitative comparison on VLM-planned tasks. CIRCA completes successive interactions and follows a more direct return path. Orange curves and arrows show return trajectories and travel directions in (b).}
\label{fig:qualitative}
\vspace{-12pt}
\end{figure}

%% file: tables/goal_precision.tex
\begin{table}[!t]
\centering
\footnotesize
\setlength{\tabcolsep}{3pt}
\scalebox{0.9}{%
\begin{tabular}{@{}l cc|cc|ccc@{}}
\toprule
& \multicolumn{2}{c|}{Sit} & \multicolumn{2}{c|}{Stand} & \multicolumn{3}{c}{Hand} \\
Method & Dist. & Head. & Dist. & Head. & Pick & Place & Part \\
& (cm) & (deg) & (cm) & (deg) & (cm) & (cm) & (cm) \\
\midrule
TRUMANS~\cite{trumans} & \cellcolor{gray!15}\textbf{5.9} & 28.9 & \cellcolor{gray!15}\textbf{4.5} & 41.4 & 7.5 & 6.3 & 7.9 \\
LINGO~\cite{lingo} & 17.6 & 42.6 & 24.3 & 67.6 & 54.3 & 44.4 & 31.8 \\
SceMoS~\cite{scemos} & 26.2 & \cellcolor{gray!15}\textbf{16.8} & 13.5 & \cellcolor{gray!15}\textbf{2.0} & 41.2 & 48.6 & 27.2 \\
CLoSD~\cite{closd} & 26.5 & 56.1 & 14.5 & 35.1 & 23.4 & 21.4 & 19.2 \\
Ours & 13.5 & 25.9 & 9.7 & 23.3 & \cellcolor{gray!15}\textbf{4.3} & \cellcolor{gray!15}\textbf{4.9} & \cellcolor{gray!15}\textbf{6.7} \\
\bottomrule
\end{tabular}%
}
\vspace{-3pt}
\caption{Goal precision on Test-120 with annotated goals. CIRCA achieves the smallest wrist-to-object distances across picking, placing, and articulated-part interactions. Lower is better for all metrics.}
\label{tab:precision}
\vspace{-8pt}
\end{table}

%% file: tables/planning.tex
\begin{table}[!t]
\centering
\footnotesize
\setlength{\tabcolsep}{3.5pt}
\scalebox{0.9}{%
\begin{tabular}{@{}l cccc@{}}
\toprule
Planning & Target & Facing & Approach & Clearance \\
method & (\%) $\uparrow$ & (\%) $\uparrow$ & (\%) $\uparrow$ & (cm) $\uparrow$ \\
\midrule
Deterministic & 38.0 & 3.4 & 28.8 & 24.3 \\
Annotations & 85.0 & 66.1 & 67.8 & 29.7 \\
Images + Annotations & 100.0 & 100.0 & 89.8 & 30.1 \\
Images (ours) & 96.0 & 81.4 & 83.1 & 32.1 \\
\bottomrule
\end{tabular}%
}
\vspace{-3pt}
\caption{Comparison of planning methods with different scene inputs. Our VLM planner achieves strong performance using scene images without additional annotations.}
\label{tab:planning}
\vspace{-8pt}
\end{table}

%% file: tables/rollout_correction.tex
\begin{table}[!t]
\centering
\footnotesize
\setlength{\tabcolsep}{4.5pt}
\scalebox{0.8}{%
\begin{tabular}{@{}l l ccccc@{}}
\toprule
\multirow{2}{*}{\shortstack[l]{Evaluation\\setting}} & \multirow{2}{*}{Method} & Episode & Subtask & Progress & Walk$\to$Sit & Sit$\to$Stand \\
& & (\%) $\uparrow$ & (\%) $\uparrow$ & (\%) $\uparrow$ & (\%) $\uparrow$ & (\%) $\uparrow$ \\
\midrule
\multirow{2}{*}{Test-120} & w/o RC & 58.3 & 72.9 & 64.6 & 42.5 & 34.2 \\
& w/ RC & 85.0 & 91.1 & 90.3 & 84.9 & 76.3 \\
\midrule
\multirow{2}{*}{Transfer-237} & w/o RC & 75.1 & 74.1 & 77.6 & 60.2 & 48.1 \\
& w/ RC & 94.1 & 95.4 & 94.3 & 90.2 & 96.3 \\
\bottomrule
\end{tabular}%
}
\vspace{-3pt}
\caption{Effect of rollout correction (RC) on long-horizon task execution. RC improves task success and enables successful execution over longer task sequences on both datasets.}
\label{tab:rolloutcorrection}
\end{table}

%% file: tables/point_cloud.tex
\begin{table}[!t]
\centering
\footnotesize
\setlength{\tabcolsep}{5.5pt}
\scalebox{1}{%
\begin{tabular}{@{}l cccc@{}}
\toprule
\multirow{2}{*}[-0.5ex]{Method} & \multicolumn{4}{c}{Surface distance (cm) $\downarrow$} \\
\cmidrule(l){2-5}
& Sit & Pick & Place & Part \\
\midrule
w/o point cloud & 0.85 & 2.16 & 3.34 & 9.37 \\
w/ point cloud & 0.21 & 2.20 & 2.84 & 6.94 \\
\bottomrule
\end{tabular}%
}
\vspace{-3pt}
\caption{Scene conditioning ablation on Test-120 with annotated tasks and the same executor. The point-cloud row averages three seeds.}
\label{tab:pointcloud}
\vspace{-10pt}
\end{table}

%% file: sec/5_conclusion.tex
\section{Conclusion}
\label{sec:conclusion}

We presented CIRCA, a hierarchical system that combines VLM planning with scene-aware motion generation for continuous human--object--scene interaction.
The VLM uses execution outcomes and interaction history to select successive subtasks and revise its activity plan.
The conditioned tokenizer incorporates route and wrist-target guidance, while the motion generator continues from the generated body state across subtasks.
During training, rollout correction teaches the MotionLM to continue from self-generated histories; all model parameters remain fixed during inference.
Experiments on TRUMANS and LINGO demonstrate improved task completion, while the scene-conditioning ablation shows closer alignment between generated motion and nearby scene surfaces.
Integrated hand refinement further uses visual and geometric feedback to refine hand--object contact.
Together, these components support sustained interaction through feedback-driven subtask planning, continuation from generated states, and adaptation to scene geometry.

%% file: sec/6_llm_statement.tex
\section*{LLM Usage Statement}
GPT-6-astra is used for visual task planning and hand grasp refinement, as well as in our InteractAgent reproduction.
It also generates target descriptions for the planned-goal evaluation, as described in \cref{sec:exp:baselines}.

Throughout the research and manuscript preparation, LLM assistants, including Codex and DeepSeek, supported discussions of method and experiment design, code implementation and debugging, experiment management and result analysis, literature search and reference checking, and drafting and editing the manuscript.
The authors take responsibility for the methods, results, references, and final presentation.

%% file: supp.tex
\clearpage
\twocolumn[
\centering
{\Large\bfseries CIRCA: Learning Scene-Grounded Motion Agents for Long-Horizon\\
Human-Object-Scene Interaction\par}
\vspace{0.8em}
{\Large\bfseries Supplementary Material\par\vspace{1.4em}}
]
\font\suppTableBold=ptmb at 8pt
\setcounter{section}{0}
\renewcommand{\theHsection}{supp.\arabic{section}}
\setcounter{table}{0}
\renewcommand{\theHtable}{supp.\arabic{table}}
\setcounter{figure}{0}
\renewcommand{\theHfigure}{supp.\arabic{figure}}
\setcounter{equation}{0}
\renewcommand{\theHequation}{supp.\arabic{equation}}
\renewcommand{\thesection}{S\arabic{section}}
\renewcommand{\thetable}{S\arabic{table}}
\renewcommand{\thefigure}{S\arabic{figure}}
\renewcommand{\theequation}{S\arabic{equation}}

\section{Additional Experiments}
\label{sec:supp:experiments}
We first test whether VLM replanning enables CIRCA to complete the user's task when the original plan is no longer feasible.
We then compare completion-based and time-based rules for switching subtasks and examine how iterative grasp refinement affects hand--object contact.

\subsection{Replanning After Execution Feedback}
\label{sec:supp:replanning}

\mypara{Blocked seat.}
We compare fixed-target execution with VLM replanning in 12 episodes across 8 scenes from the LINGO dataset~\cite{lingo}.
Episode success requires the character to complete every subtask: approach a seat of the requested type, sit down, stand back up, and walk to a specified destination.
Both policies use the same MotionLM and share the motion generated during the approach to the planned seat.
We then place an obstacle and provide both policies with an overhead image and executor feedback stating that the seat is blocked.
The fixed-target policy stops in all 12 episodes.
With replanning, GPT-6 Astra~\cite{openai2026astra} selects an alternative seat in all 12 episodes.
The character sits on the new seat in 11 and completes the full episode in 7 (Table~\ref{tab:supp:replanning}a).

\suppressfloats[t]
\begin{table}[t]
\centering
\footnotesize
\setlength{\tabcolsep}{3pt}
\begin{tabular*}{\columnwidth}{@{}l@{\extracolsep{\fill}}ccc@{}}
\toprule
{\suppTableBold (a) Blocked seat} & Selected & Sat on the & Completed the \\
Method & another seat & new seat & full episode \\
\midrule
Fixed seat & \textemdash & 0/12 & 0/12 \\
Replan: GPT-6 Astra & 12/12 & 11/12 & 7/12 \\
Replan: Qwen3.8-27B & 12/12 & 10/12 & 7/12 \\
\addlinespace[\smallskipamount]
\midrule
{\suppTableBold (b) Empty cabinet} & Selected the & Reached the & Completed the \\
Method & requested object & requested object & full episode \\
\midrule
Fixed rule & 12/24 & \textemdash & \textemdash \\
Replan: GPT-6 Astra & 24/24 & 24/24 & 23/24 \\
Replan: Qwen3.8-27B & 24/24 & 24/24 & 18/24 \\
\bottomrule
\end{tabular*}
\caption{Replanning when the intended seat is blocked (a) or the requested object is absent from the cabinet (b).
Dashes: the fixed-seat policy cannot switch seats; the fixed-left rule is evaluated only on object choice.}
\label{tab:supp:replanning}
\end{table}
\input{tables/open_loop}

\mypara{Empty cabinet.}
The task is to bring the requested cup or water bottle to the dining table. The initial plan is to retrieve it from the cabinet.
The executor reports only that the cabinet door has opened; the planner must infer from the image that the cabinet is empty and locate the requested object on the counter below.
For each layout, we issue requests on the same image, swap the objects, and repeat the requests.
The VLM planner (GPT-6 Astra) selects the requested object in all 24 trials, compared with 12 for the fixed rule, which always selects the left side of the counter (Table~\ref{tab:supp:replanning}b).
The full episode succeeds in 23 of 24 trials.

We also repeat both experiments with Qwen3.8-27B~\cite{qwen38modelcard} running locally as the planner, keeping the motion executor unchanged.
CIRCA completes the full seating task in 7 of 12 episodes and the full cabinet task in 18 of 24 trials, showing that it can replan and execute these tasks without relying on an online service or a closed-source VLM.

\subsection{Arrival-Based Subtask Switching}
\label{sec:supp:switching}
On Test-120, we keep the subtask sequence, spatial goals, and MotionLM fixed and vary how the executor determines when to advance to the next subtask (Table~\ref{tab:openloop}).
For goal-directed interactions, the arrival-based rule advances when the generated motion meets the subtask's completion criterion.
The two timed rules instead advance after the recorded subtask duration or after the full time budget, regardless of completion.
Compared with switching at the recorded duration, arrival-based switching completes more target subtasks (243.3 vs.\ 206.7).
Compared with using the full time budget, it completes nearly as many episodes (99.7 vs.\ 100.7) with 31\% fewer generated frames and a lower collision rate (11.9\% vs.\ 16.4\%).

\subsection{Hand Grasp Refinement}
\label{sec:exp:grasp}

\suppressfloats[t]
\setcounter{topnumber}{1}
\input{tables/hand_grasp}

\begin{figure}[t]
\centering
\captionsetup{skip=3pt}
\includegraphics[width=0.85\columnwidth]{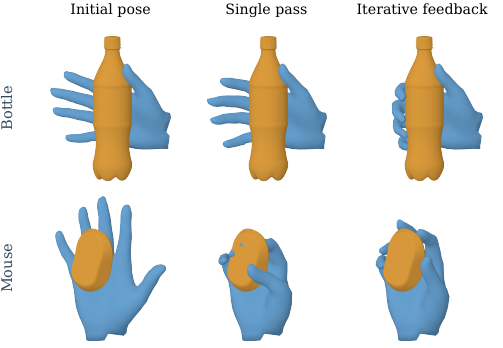}\par
\caption{Hand poses for a bottle and a computer mouse before refinement, after one VLM prediction, and after iterative refinement with visual and geometric feedback.}
\label{fig:handgrasp}
\vspace{-5pt}
\end{figure}

\mypara{Refinement procedure.}
For object grasping, we refine finger articulation with a VLM agent conditioned on the hand--object configuration.
Given the wrist pose and object geometry, the agent observes multi-view renderings and outputs finger joint angles while keeping the wrist and body fixed.
Each update produces new images and geometric feedback on contact distances, penetration, and joint limits.
Based on the updated renderings and geometric feedback, the agent decides whether to further adjust the finger joints or terminate refinement.
A bimanual temporal VAE encodes the current hand pose and the refined grasp pose into latent representations.
We interpolate between these representations over time and decode the intermediate states to generate a smooth transition in finger articulation.

\mypara{Evaluation.}
We evaluate 30 hand--object configurations from TRUMANS recordings across six object categories.
Starting from an open hand, we compare geometric optimization using Adam~\cite{kingma2015adam} for 30 steps, a single VLM prediction, and iterative VLM refinement with agent-determined stopping.
Table~\ref{tab:handgrasp} reports finger--object contact distance, maximum penetration, and joint-limit violation.
Contact distance is the larger of the thumb's surface distance and the smallest surface distance among the other fingers, each measured as the 10th percentile over distal vertices.
Joint-limit violation measures angular excess beyond anatomical limits.

Iterative feedback reduces the contact distance from \SI{12.91}{mm} to \SI{2.09}{mm} and penetration from \SI{6.86}{mm} to \SI{1.78}{mm} relative to a single prediction.
Compared with geometric optimization, the final poses also have smaller contact distances and lower joint-limit violation, with penetration reduced by 70\%.

\section{Experimental Details}
\subsection{Baseline Adaptations and Evaluation Protocol}
\label{sec:supp:protocol}

\mypara{Baseline adaptations.}
We retrain TRUMANS~\cite{trumans}, LINGO~\cite{lingo}, and SceMoS~\cite{scemos} on the same TRUMANS split as CIRCA.
TRUMANS follows the route through successive pelvis waypoints and uses its hand models for object targets.
LINGO retains its local steering but uses the supplied route and subtask sequence in place of its own planner.
For SceMoS, the executor sets the horizontal pelvis trajectory and heading; the model predicts pelvis height and body pose.
CLoSD~\cite{closd} uses its released controller with pelvis targets for locomotion and wrist targets for hand interactions, including articulated parts.
InteractAgent~\cite{interactagent} instead plans from task text and scene images without access to goal coordinates or routes.
We use GPT-6 Astra~\cite{openai2026astra} for its planning and reflection and retain the released Motion-Agent executor.

\mypara{Task success.}
Across all methods, we evaluate the generated motion at \SI{30}{Hz} using the same task-specific success criteria.
Sitting and standing require a frame in which the pelvis is within \SI{15}{cm} horizontally and \SI{10}{cm} vertically of the target, the heading error is at most \SI{45}{\degree}, and the lower foot is within \SI{10}{cm} of the floor.
For sitting, the mean angle of the two thighs from the downward vertical must also reach \SI{40}{\degree}.
Picking, placing, and operating an articulated part require the designated wrist to come within \SI{10}{cm} of the target point.
A goal-directed subtask must meet its criterion within its frame budget; a subtask skipped because a prerequisite failed counts as unsuccessful.
Subtask success is the percentage of goal-directed interaction subtasks completed successfully.
An episode succeeds only if every subtask in the sequence is completed.
Goal accuracy is the percentage of goal-directed subtasks in which the pelvis or designated wrist comes within \SI{25}{cm} of its target.

\mypara{Motion quality.}
Collision is the percentage of executed subtasks in which a body vertex penetrates the initial scene geometry by more than \SI{8}{cm} in any frame.
We exempt seated contact at the pelvis and upper legs and hand contact within \SI{15}{cm} of the interaction target.
Skate is the fraction of frame transitions in which an ankle or toe moves horizontally faster than \SI{0.75}{m/s} while less than \SI{5}{cm} above the floor.
For FID on Test-120, we compare generated and recorded motions in 64-frame windows with a stride of 32 frames, using a frozen motion encoder trained contrastively on the TRUMANS training split.

\subsection{VLM Planning and Grounding}

\mypara{Planner input and output.}
At the start of an episode, the VLM uses the user's instruction and the initial scene views to form a coarse activity plan and propose an ordered sequence of subtasks.
The executor carries out the first subtask; the remaining subtasks provide look-ahead for motion transitions.
After a subtask completes or times out, the system supplies the VLM with the previous plan, the executor's feedback, and updated scene views.
The VLM uses this information to confirm or revise the plan and select the next subtask.
For navigation subtasks, the planner selects waypoints in the top-down view, and the system maps them to the ground plane.

\mypara{Planning evaluation.}
Table~3 of the main paper compares four planning methods on 59 sitting and 41 placing instructions.
We score target selection on all 100 tasks: the predicted point must lie within the annotated box of any acceptable target.
We score facing and approach on all 59 sitting tasks, counting an incorrect target as a failure for both metrics.
Facing requires a predicted heading within \SI{45}{\degree} of the annotated direction; approach requires a stance on the open side of the seat, within \SI{90}{\degree} of its opening direction.
We compare route clearance on the same 31 tasks for which all four methods selected a correct target and returned a route.
We sample each route at equal intervals, measure the distance to the nearest obstacle at each point, and average first over points and then over tasks.

\mypara{Replanning example.}
The upper refrigerator door remains closed after the character pulls its handle.
Given this feedback, the planner selects the lower handle for the next attempt.

\begin{quote}\small\raggedright
\textit{Planner input.}\par
User instruction: Get ready to meet a client at the office.\\
Planner memory: Set out a drink and a booklet, then meet the client in the corridor.\\
Executor feedback: At the refrigerator, facing the doors. The upper handle was pulled, but the door stayed closed. No drink has been retrieved.\\
Views: Office from above; refrigerator from the character's viewpoint (832 by 444 pixels).\\
Revise the remaining activity plan. List the next few physical subtasks in order. For the first subtask, name the target and give a pixel on it in the refrigerator view, measured from the top left. Return compact JSON: plan, subtasks, target, pixel.
\end{quote}

\begin{quote}\footnotesize\ttfamily\raggedright
{\normalfont\small\itshape Planner reply.\par}
\{"plan": "Set out a drink and a booklet, then meet the client in the corridor.",\\
"subtasks": ["Pull the lower refrigerator door handle to open it.", "Take out a drink and close the refrigerator door.", "Place the drink at the meeting table.", "Collect a booklet from the bookcase and place it beside the drink.", "Go to the corridor to meet the client."],\\
"target": "Lower refrigerator door handle",\\
"pixel": [451,304]\}
\end{quote}
The camera ray through the selected pixel intersects the scene mesh to give the wrist target for the pull.
Picking up the drink remains provisional until the next observation confirms that the lower door has opened and a drink is visible.

\subsection{Motion Training}
\label{sec:supp:motion}

\mypara{Motion tokenizer.}
At \SI{30}{Hz}, the tokenizer represents 64 motion frames with 16 discrete codes from a codebook of size 512.
The decoder receives four preceding body frames as well as the pelvis route and wrist targets.
We train on pairs of windows offset by 32 frames, so the second window starts where the executor would request its next prediction.
During counterfactual training, we keep the motion codes fixed and perturb either the pelvis route or a wrist target.
For the pelvis route, we scale the horizontal speed by a factor of 0.8--1.2 and gradually introduce up to \SI{30}{\degree} of additional turning over the window; for a wrist target, we shift its position by \SIrange[range-phrase=--,range-units=single]{5}{15}{cm}.
We train the tokenizer for 30,000 updates with 128 window pairs per update and a learning rate of $10^{-4}$, then freeze it.

\mypara{Scene encoding.}
At each prediction step, we sample scene points from a 3D region around the character.
The region covers a \SI{3}{m}~$\times$~\SI{3}{m} area centered on the pelvis in the ground plane and extends vertically from \SI{0.05}{m} below the floor to \SI{2.5}{m} above it.
We sample 24,000 points from mesh surfaces within this region and voxelize them at \SI{2.5}{cm} resolution.
A frozen Sonata encoder~\cite{sonata} produces 512-dimensional features, which a trainable two-layer MLP projects into scene tokens for the MotionLM.

\mypara{MotionLM training.}
We initialize the MotionLM from SpatialLM1.1-Llama-1B~\cite{spatiallm}.
Given scene features, 32 frames of body history and the current task, it predicts the 16 codes for the next window.
We use AdamW~\cite{loshchilov2019adamw} with a batch size of 16 and peak learning rates of $10^{-5}$ for the pretrained backbone and point-cloud projector, and $10^{-4}$ for the new motion embeddings and body-history projection.
The MotionLM is trained for 40,000 updates with a linear warmup over the first 1,200 updates and cosine decay thereafter.
We then collect rollouts from the supervised model and use the resulting data for 10,000 correction updates.
Each correction batch contains eight examples with recorded histories and eight with generated histories.
We halve peak learning rates during correction.
On a single NVIDIA A100 (\SI{80}{GB}) GPU, the supervised and correction updates take \SI{12.4}{h} and \SI{3.7}{h}, respectively.
Collecting rollouts and constructing their training targets takes a further \SI{2.9}{h}.

{\small
\bibliographystyle{ieeenat_fullname}
\bibliography{main,refs_paper2,supp_models}}

%% file: tables/open_loop.tex
\begin{table}[!t]
\centering
\footnotesize
\setlength{\tabcolsep}{2.5pt}
\begin{tabular*}{\columnwidth}{@{}l@{\extracolsep{\fill}}cccc@{}}
\toprule
& Completed & Completed & Frames & Collision \\
Switching rule & episodes $\uparrow$ & subtasks $\uparrow$ & $\downarrow$ & (\%) $\downarrow$ \\
\midrule
On arrival & 99.7 & 243.3 & 42.0k & 11.9 \\
At recorded duration & 73.0 & 206.7 & 41.1k & 13.2 \\
At time limit & 100.7 & 245.0 & 60.9k & 16.4 \\
\bottomrule
\end{tabular*}
\vspace{-3pt}
\caption{Subtask switching on Test-120.
Each run includes 120 episodes and 269 goal-directed subtasks.
Results are averaged over three seeds.}
\label{tab:openloop}
\vspace{-8pt}
\end{table}

%% file: tables/hand_grasp.tex
\begin{table}[t]
\centering
\footnotesize
\setlength{\tabcolsep}{3pt}
\begin{tabular}{@{}l ccc@{}}
\toprule
& Finger--object & Max. & Joint-limit \\
& distance & penetration & violation \\
Method & (mm) $\downarrow$ & (mm) $\downarrow$ & ($^\circ$) $\downarrow$ \\
\midrule
Initial pose & 50.36 & 1.79 & 0.00 \\
Geometric optimization & 3.05 & 5.86 & 17.52 \\
VLM, single pass & 12.91 & 6.86 & 7.16 \\
VLM, iterative feedback & 2.09 & 1.78 & 6.95 \\
\bottomrule
\end{tabular}
\vspace{-3pt}
\caption{Hand grasp refinement on 30 hand--object configurations across six object categories. Iterative feedback improves finger contact and reduces penetration relative to a single VLM prediction.}
\label{tab:handgrasp}
\vspace{-8pt}
\end{table}